%% file: main.tex
\documentclass[11pt,letterpaper]{article}
\usepackage[T1]{fontenc}
\usepackage[utf8]{inputenc}
\usepackage[margin=1in]{geometry}
\usepackage{lmodern}
\usepackage{amsmath,amssymb,graphicx,booktabs}
\usepackage[numbers,sort&compress]{natbib}
\usepackage{algorithm}
\usepackage{algorithmic}
\usepackage[hidelinks]{hyperref}
\date{}
\title{Efficient 3D Human Mesh Recovery via Shortcut Score-Guided Diffusion}
\author{Mingkang Ma \quad Jianfu Zhang \quad Liqing Zhang \quad Yiyi Zhang\\[3pt]
\small School of Computer Science, Shanghai Jiao Tong University, Shanghai, China}
\begin{document}
\maketitle
\begin{abstract}
Diffusion-based refinement improves monocular 3D human mesh recovery by fitting an initial body pose to observed keypoints, but repeated denoising can cost more time than the initial regression. We introduce FastScoreHMR, a step-size-conditioned denoiser for the inversion and sampling procedure used by ScoreHMR. A self-consistency objective relates one large denoising step to two smaller ones, and keypoint-guided refinement adjusts the pose using the observed image. On 3DPW, FastScoreHMR reduces refinement time from 50 to 2.5 ms per frame while increasing Procrustes-aligned mean per-joint position error from 51.1 to 51.4 mm. Including the HMR 2.0b initialization, the reported latency falls from approximately 75 to 27.5 ms per frame, a $2.7\times$ end-to-end speedup. Code is available at \url{https://anonymous.4open.science/r/FastScoreHMR-3B2B/}.
\end{abstract}
\input{paper}
\bibliographystyle{unsrtnat}
\bibliography{references}
\end{document}

%% file: paper.tex
\section{Introduction}
\label{sec:intro}
Recovering 3D human meshes from monocular images has broad applications in human--robot interaction~\citep{human-robot}, digital humans~\citep{digital-human}, and augmented or virtual reality~\citep{VRAR}. Despite significant progress, achieving high accuracy while maintaining computational efficiency remains a major challenge.
In practice, this problem is often operationalized by estimating a compact parametric body model from a single image, most prominently SMPL.
SMPL~\citep{SMPLpaper} provides an expressive parametric representation of the human body with a set of low-rank parameters. Estimating these parameters from monocular images is commonly done through regression~\citep{hkmr_re,HMR_re,HMR2_re} or optimization~\citep{SMPLify_op,SMPLx_op,video_op}. Pure optimization methods often fall into local minima, are sensitive to initialization, and are computationally expensive. To mitigate these issues, hybrid methods combine regression with optimization \citep{EFT_reop,SPIN_reop,ProHMRpaper}, where regressed estimates are refined using additional 2D cues. However, such refinements remain costly and rely heavily on carefully designed priors to produce plausible solutions.

Diffusion models~\citep{ho2020denoising,song2021scorebased} have recently emerged as powerful generative frameworks capable of modeling complex data distributions. Score-Guided Human Mesh Recovery (ScoreHMR) \citep{ScoreHMRpaper} applies diffusion to capture the conditional distribution of plausible human poses from a monocular image, achieving state-of-the-art precision and demonstrating the effectiveness of diffusion models for estimating SMPL parameters in 3D human mesh recovery. However, this precision comes at a substantial computational cost: the iterative refinement process requires hundreds of sampling steps, making inference prohibitively slow for real-world, latency-sensitive applications.

\begin{figure}[!htb]
  \begin{minipage}[b]{1.0\linewidth}
  \centering
  \centerline{\includegraphics[width=0.95\linewidth]{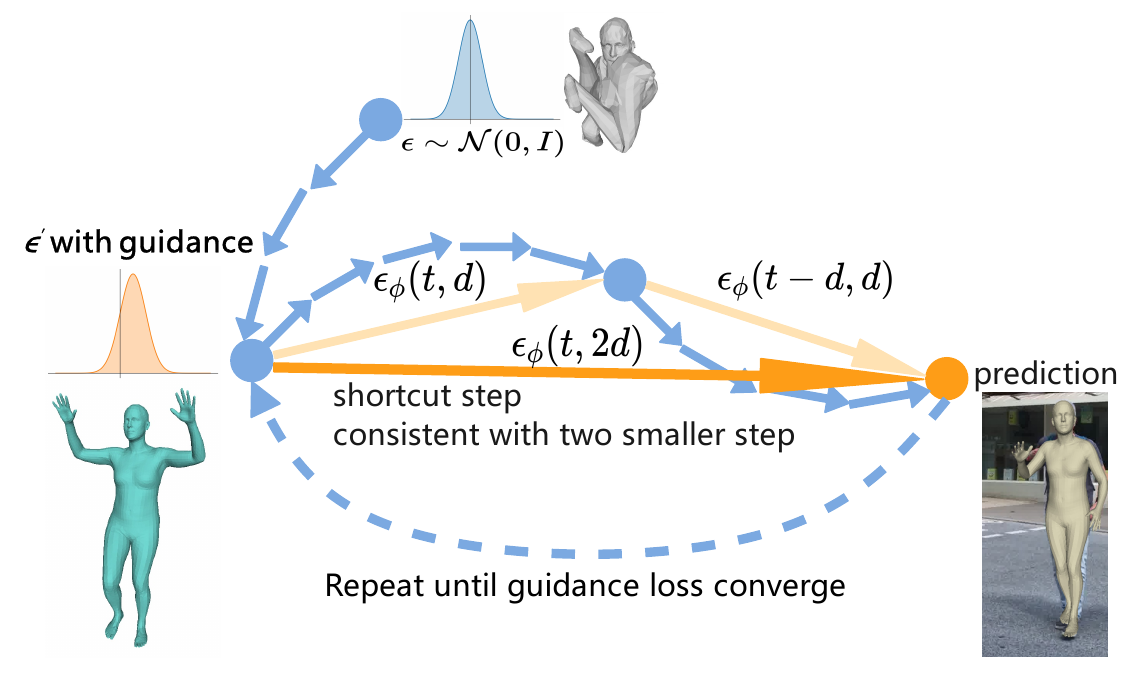}}
  
  \caption{Overview of FastScoreHMR. \textbf{Blue solid line:} standard diffusion denoising process, used to train the model with a unit step size. \textbf{Orange lines:} training with a doubled step size by enforcing consistency between one large step and two consecutive smaller steps, which enables shortcut sampling with larger step sizes. \textbf{Blue dashed line:} optimization loop, where the noise distribution is updated based on 2D keypoint guidance, and the inversion--sampling cycle is repeated until the guidance loss converges.}
  \label{overview}

\end{minipage}
\end{figure}

We introduce FastScoreHMR to reduce the number of denoising steps needed to refine a monocular pose estimate. Following shortcut diffusion models \citep{shortcutpaper}, we train a denoiser conditioned on both noise level and step size. The training objective relates a large denoising step to two smaller steps. Large steps can amplify errors in the low-dimensional pose representation, so we adapt the inversion and sampling procedure to retain guidance from observed 2D keypoints. Figure~\ref{overview} illustrates the training objective and refinement loop.

We make three contributions.
\begin{itemize}
    \item We train a denoiser to refine low-dimensional body-pose parameters at multiple step sizes within the ScoreHMR framework.

    \item We evaluate how the choice of clean pose estimate affects guided inversion and denoising when only a few steps are available.

    \item On 3DPW, FastScoreHMR reduces diffusion refinement time from 50 to 2.5 ms per frame. Including the HMR 2.0b initialization, this is an approximately $2.7\times$ end-to-end speedup, with PA-MPJPE increasing by 0.3 mm.
\end{itemize}

\section{Related Work and Background}

\paragraph{SMPL body model.}

SMPL \citep{SMPLpaper} is a parametric human body model that maps pose parameters $\theta \in \mathbb{R}^{24 \times 3}$ (axis-angle rotations for 23 joints and global orientation) and shape parameters $\beta \in \mathbb{R}^{10}$ to a 3D human mesh $M \in \mathbb{R}^{6890 \times 3}$:
\begin{equation}
    M=\mathcal{M}(\theta, \beta)
\end{equation}
3D joints $J \in \mathbb{R}^{K \times 3}$ can be regressed from the mesh via a linear regressor $W$: $J = WM$.

\paragraph{Diffusion models.}

The core idea of diffusion models is to learn a process that reverses a predefined forward noising process. In DDPM \citep{ho2020denoising}, this forward process is Markovian, gradually adding Gaussian noise to a data sample $\mathbf{x}_0$ over $T$ steps according to a variance schedule $\beta_1, \ldots, \beta_T$:
$q\left(\mathbf{x}_{t} \mid \mathbf{x}_{t-1}\right)=\mathcal{N}\left(\mathbf{x}_{t} ; \sqrt{1-\beta_{t}} \mathbf{x}_{t-1}, \beta_{t} \mathbf{I}\right)$. The reverse process is learned by a neural network $\epsilon_\phi$ trained to predict the noise $\epsilon$ added at each timestep.

While DDPM produces high-quality samples, it's computationally slow. DDIM~\citep{ddpm} addresses this limitation by defining a non-Markovian forward process. The DDIM reverse process is derived by considering the following formulation:
\begin{equation}
    \mathbf{x}_{t-1}=\sqrt{\bar{\alpha}_{t-1}} \hat{\mathbf{x}}_{0}\left(\mathbf{x}_{t}\right)+\sqrt{1-\bar{\alpha}_{t-1}-\sigma_{t}} \epsilon_{\phi}\left(\mathbf{x}_{t}, t\right)+\sigma_{t}\textbf{z}  
\end{equation}
where $\mathbf{z} \sim \mathcal{N}(\mathbf{0}, \mathbf{I})$ and $\sigma_t$ is a hyperparameter.

By setting $\sigma_t = 0$ for all $t$, the reverse process becomes deterministic. This leads to the DDIM sampling rule: $\mathbf{x}_{t-1}=\sqrt{\bar{\alpha}_{t-1}} \hat{\mathbf{x}}_{0}\left(\mathbf{x}_{t}\right)+\sqrt{1-\bar{\alpha}_{t-1}} \epsilon_{\phi}\left(\mathbf{x}_{t}, t\right)$, where the prediction of $\mathbf{x}_0$ is given by: $\hat{\mathbf{x}}_{0}\left(\mathbf{x}_{t}\right)=\frac{1}{\sqrt{\bar{\alpha}_{t}}}\left(\mathbf{x}_{t}-\sqrt{1-\bar{\alpha}_{t}} \epsilon_{\phi}\left(\mathbf{x}_{t}, t\right)\right)$. This inversion property is fundamental to FastScoreHMR.

\paragraph{Human mesh recovery with diffusion.}
\label{ScoreHMR}
Diffusion-based methods have recently advanced 3D human pose analysis, yielding notable performance gains \citep{zhou2023diff3dhpe,ji20243d,ScoreHMRpaper}. ScoreHMR \citep{ScoreHMRpaper}, a diffusion-based iterative refinement approach, achieves state-of-the-art results in human mesh recovery.

ScoreHMR addresses the inverse problem of fitting a parametric human body model (SMPL) to 2D keypoint detections $\mathbf{y}_{kp}$. The goal is to refine an initial regression estimate $\mathbf{x}_{reg}$ from any off-the-shelf regression network such as \citep{HMR_re,HMR2_re,ProHMRpaper} by leveraging a pre-trained diffusion model as a learned prior and guiding its denoising process with an observation-specific score. 

\begin{algorithm}[!htb]
\caption{Shortcut Model Training for FastScoreHMR}
\label{alg:shortcut}
\begin{algorithmic}[1]
\REQUIRE Training dataset of $\mathbf{x}_0$, image features $\mathbf{c}$.
\ENSURE Shortcut model $\epsilon_{\phi}(\mathbf{x}_t, t, d, \mathbf{c})$.
\STATE Initialize model $\phi$
\WHILE{not converged}
\STATE Sample $\mathbf{x}_0$, $\mathbf{c}$ from training data
\STATE Sample $t \sim \mathcal{U}[1, T]$
\STATE Sample $d \sim p(d)$ \COMMENT{$p(d=1)=1-k$, $p(d>1)=k$}
\STATE $\mathbf{x}_t \gets$ Add noise to $\mathbf{x}_0$ using the forward diffusion process at timestep $t$
\STATE $\hat{\epsilon} \gets \epsilon_{\phi}(\mathbf{x}_{t}, t, d, \mathbf{c})$
\STATE Compute $\mathcal{L}^S(\phi)$ based on \eqref{eq:shortcut-loss} and \eqref{eq:shortcut-target}
\STATE Update $\phi$ to minimize $\mathcal{L}$ via gradient descent
\STATE Update EMA parameters: $\phi^- \gets \tau \cdot \phi^- + (1 - \tau) \cdot \phi$
\ENDWHILE
\end{algorithmic}
\end{algorithm}

\section{Shortcut Score-Guided Refinement}
\label{sec:method}
\subsection{Limitations of Applying Diffusion on SMPL}
Denoising errors can accumulate over successive steps. In a compact SMPL representation, a small error in a pose parameter can displace joints farther down the kinematic chain. This makes mesh recovery sensitive to the choice of refinement step size.

We first test consistency distillation \citep{song2023consistencymodels} by replacing the teacher denoiser in the inversion--sampling loop and retaining its guidance rule. The distilled model requires fewer steps, but its reconstruction error is sensitive to changes in noise level and guidance strength. Table~\ref{tab:comparison} reports the best trade-off we observed for this baseline.

\subsection{Our Method: FastScoreHMR}

\label{shortcutmodel}

We therefore motivate a different design philosophy: rather than fine-tuning a diffusion model to imitate few-step trajectories, we should directly train a shortcut denoiser that is optimized for the score-guided inversion--sampling process under a target step size.

Therefore, we present FastScoreHMR, an efficient one-stage framework for 3D human mesh recovery that enables budget-aware inference. The method introduces a shortcut-based diffusion steering process, where the noise distribution is adapted with 2D keypoint guidance, and applies self-consistency during denoising to improve sample efficiency.

To this end, we adopt an end-to-end training strategy inspired by shortcut diffusion models~\citep{shortcutpaper}. A single network is trained to denoise under variable step sizes by conditioning on both the noise level $t$ and step size $d$. This allows the model to ``jump'' forward along the denoising trajectory, with one large step equivalent to two smaller steps of half the size.

Formally, $\epsilon_\phi$ takes as input $(\mathbf{x}_t, t, d, \mathbf{c})$, where $\mathbf{x}_t$ is the noisy pose representation, $t$ is the diffusion timestep, $d$ is the shortcut step size, and $\mathbf{c}$ are image features. The training process is outlined in Algorithm \ref{alg:shortcut}.

For each training batch, we sample a clean pose $\mathbf{x}_0$, its corresponding image features $\mathbf{c}$, and a random timestep $t$. We also sample a step size $d$. With probability $k$, $d$ is sampled from a set of discrete, larger step sizes $\{2,4,8,16,32,64\}$; otherwise, $d=1$ (single step). We corrupt $\mathbf{x}_0$ to $\mathbf{x}_t$ using the forward diffusion process and use the network $\epsilon_\phi(\mathbf{x}_t, t, d, \mathbf{c})$ to predict the noise.
The overall training objective is:
\begin{equation}
\label{eq:shortcut-loss}
\begin{aligned}
    \mathcal{L}^{S}(\phi)=\mathbb{E}_{\mathbf{x}_{0}, \mathbf{c}, t, d}[\underbrace{\left\|\epsilon_{\phi}\left(\mathbf{x}_{t}, t, 1, \mathbf{c}\right)-\epsilon\right\|^{2}}_{\text{Unit-step noise prediction}}
    \\+\underbrace{\left\|\epsilon_{\phi}\left(\mathbf{x}_{t}, t, 2 d, \mathbf{c}\right)-\epsilon_{\text {target }}\right\|^{2}}_{\text{Self-consistency}}]
\end{aligned}
\end{equation}
where the self-consistency target $\epsilon_{\text{target}}$ is constructed by first taking two half-steps using the model's own predictions and then solving for the equivalent single-step noise. More precisely, predict the first half-step: $\hat{\epsilon}^{(1)} = \epsilon_\phi(\mathbf{x}_t, t, d, \mathbf{c})$ and compute the intermediate state via DDIM update: $\mathbf{x}_{t-d} = \sqrt{\bar{\alpha}_{t-d}} \left( \frac{\mathbf{x}_t - \sqrt{1-\bar{\alpha}_t} \hat{\epsilon}^{(1)}}{\sqrt{\bar{\alpha}_t}} \right) + \sqrt{1 - \bar{\alpha}_{t-d}} \hat{\epsilon}^{(1)}$. Then predict the second half-step: $\hat{\epsilon}^{(2)} = \epsilon_\phi(\mathbf{x}_{t-d}, t-d, d, \mathbf{c})$ and compute the final state $\mathbf{x}_{t-2d}$ via the same DDIM update process. Finally, solve for the target noise $\epsilon_{\text{target}}$ that would produce $\mathbf{x}_{t-2d}$ from $\mathbf{x}_t$ in a single step of size $2d$ using the DDIM formulation:
\begin{equation}
\label{eq:shortcut-target}
    \epsilon_{\text {target }}=\frac{\mathbf{x}_{t}-\sqrt{\bar{\alpha}_{t}}\left(\frac{\mathbf{x}_{t-2 d}}{\sqrt{\bar{\alpha}}_{t-2 d}}\right)}{\sqrt{1-\bar{\alpha}_{t}}}
\end{equation}
This formulation ensures that the self-consistency target is mathematically equivalent to taking two smaller steps under the DDIM framework, providing a better long-step-size sampling ability.

Without loss of generality, FastScoreHMR only models $\mathbf{x}_0 = \theta \in \mathbb{R}^{144}$, represented in 6D rotation format. The denoising model $\epsilon_\phi(\mathbf{x}_t, t, d, \mathbf{c})$ is implemented as an MLP that operates on the noisy input $\mathbf{x}_t$, the timestep $t$, the step size $d$, and image features $\mathbf{c}$ extracted from a frozen, pre-trained regression network backbone \citep{ProHMRpaper,PAREpaper}. The model is trained on datasets with pseudo ground-truth SMPL annotations.

During sampling, we found through experimentation that setting $d$ equal to the current timestep $t$ always yields the best results. This approach ensures that the output target of the shortcut model remains consistent with the original diffusion model, while providing better prediction accuracy at larger $t$ values.

After getting a shortcut model $\epsilon_\phi(\mathbf{x}_t, t, d, \mathbf{c})$, we begin to refine $\mathbf{x}_{reg}$. Inspired by \citep{ScoreHMRpaper}, we begin with the inversion of the current parameters $\mathbf{x}_{init}$ (initialized as $\mathbf{x}_{reg}$) into the latent space of the diffusion model at a specific noise level $\tau$ via deterministic DDIM inversion:
\begin{equation}
\label{forward}
\mathbf{x}_{t+1} = \sqrt{\alpha_{t+1}} \hat{\mathbf{x}}_0(\mathbf{x}_t) + \sqrt{1 - \alpha_{t+1}} \epsilon_\phi(\mathbf{x}_t, t, t, I).
\end{equation}
Subsequently, a guided denoising process is performed from $t = \tau$ down to $t=0$. At each denoising step $t$, the algorithm first predicts the noise $\tilde{\epsilon} = \epsilon_\phi(\mathbf{x}_t, t, t, I)$ and estimates the corresponding clean parameters $\tilde{\mathbf{x}}_0$. The keypoint reprojection guidance loss $\mathcal{L}_{repr}$ is then computed to measure misalignment:
\begin{equation}
\mathcal{L}_{repr} = \mathbf{y}_{conf} \left\| \Pi_K(W\mathcal{M}(\tilde{\mathbf{x}}_0, \beta) + \gamma) - \mathbf{y}_{kp} \right\|_2^2.
\end{equation}
If this loss is below a threshold $\lambda_{thr}$, the loop terminates early. Otherwise, the score of this loss is used to steer the diffusion model's noise prediction, creating a modified prediction $\tilde{\epsilon}'$:
\begin{equation}
\tilde{\epsilon}' = \tilde{\epsilon} + \rho \sqrt{1 - \alpha_t} \nabla_{\mathbf{x}_t} \mathcal{L}_{repr}.
\end{equation}
This modified prediction is then used to execute the standard DDIM sampling step, updating the latent state $\mathbf{x}_{t-\Delta t}$ using equations below:
\begin{equation}
\label{sample}
    \begin{aligned}\hat{\mathbf{x}}_{0}^{\prime}\left(\mathbf{x}_{t}\right) & =\frac{1}{\sqrt{\alpha_{t}}}\left(\mathbf{x}_{t}-\sqrt{1-\alpha_{t}} \epsilon^{\prime}\right), \\\mathbf{x}_{t-\Delta t} & =\sqrt{\alpha_{t-\Delta t}} \hat{\mathbf{x}}_{0}^{\prime}\left(\mathbf{x}_{t}\right)+\sqrt{1-\alpha_{t-\Delta t}} \epsilon^{\prime} .\end{aligned}
\end{equation}
The camera translation $\gamma$ is jointly optimized by minimizing $\mathcal{L}_{repr}$. This entire inversion-and-sampling loop is repeated for a fixed number of iterations, $S_{max}$, or until convergence, achieving diffusion steering.
We find that the performance is largely insensitive to increases in iteration count  $S_{max}$ across almost all combinations of settings. Consequently, we set the iteration count to 1 to maximize computational efficiency. 

\begin{table}[!htb]
\centering
\caption{Comparison of Different \(x_0\) Computation Strategies on 3DPW Dataset. Errors are in mm.}
\label{tab:x0_ablation}
\begin{tabular}{lcc}
\toprule
Method & MPJPE (\(\downarrow\)) & PA-MPJPE (\(\downarrow\)) \\
\midrule
Frozen \(x_{\text{init}}\) & 83.1 & 57.1 \\
Frozen \(x_0\) from inversion & 79.5 & 52.1 \\
Update \(x_0\) w/o guidance & 79.0 & 53.2 \\
Update \(x_0\) w guidance & 95.6 & 55.5 \\
\bottomrule
\end{tabular}

\end{table}

\section{Experiments}

\subsection{Experimental Setup}
\textbf{Training.} For training the shortcut model, widely adopted benchmarks such as MPI-INF-3DHP \citep{MPI-INF-3DHP_data} and COCO \citep{COCO_data} are utilized. When training, we use pseudo ground-truth from EFT \citep{EFT_reop} and image features from PARE \citep{PAREpaper}.\\
\textbf{Evaluation dataset and Metrics.}  We compare our method with existing regressors, classic and learned optimization methods on 3DPW \citep{3DPW_data}. We evaluate the prediction accuracy of the model using the widely adopted PA-MPJPE metric. Furthermore, since our method emphasizes inference-time performance, we employ single-frame inference time to measure this capability.\\
\textbf{Evaluation setup.} We use the highly accurate HMR 2.0 \citep{HMR2_re} as our starting point. For experiments with HMR 2.0, we use the HMR 2.0b model. For fair comparison, all optimization methods are based on HMR 2.0b predictions.\\
\textbf{Parameter settings.} Through experiments, the values of some tunable parameters are set as follows: During training, the probability $k$ in Algorithm \ref{alg:shortcut} is set to 0.25, and the EMA rate $\tau$ is set to 0.995; during sampling, $\rho$ adjusting noise steering in \eqref{sample} is set to 0.5, and $\lambda_{\mathrm{thr}}$ controlling early-stop is set to $10^{-5}$.

\subsection{Ablation Studies}

\label{sec:ablation}
First, we provide an ablation study of FastScoreHMR. As described in Sec.~\ref{shortcutmodel}, we train a shortcut model and manage to use the model to implement FastScoreHMR. Due to the shortcut model requiring fewer sampling steps, ScoreHMR's approach of extensively using guidance for optimization leads to suboptimal results, making it necessary to redesign the guided inversion-denoising process. Through evaluation on the 3DPW dataset, we observe that the computation of $\hat{\mathbf{x}}_{0}^{\prime}$ in ~\eqref{sample} significantly influences the output quality of the shortcut model. To investigate this effect, we compare four alternative strategies for obtaining $\hat{\mathbf{x}}_{0}^{\prime}$: (I) using the frozen initial value $x_{init}$; (II) using a frozen initial $\hat{x}_0$ obtained after the DDIM inversion iterations in ~\eqref{forward}; (III) updating $x_0$ using the predicted noise without guidance; (IV) updating $x_0$ using the guided noise prediction (the original approach). We evaluate these four variants on the 3DPW dataset and report the MPJPE and PA-MPJPE metrics in Table \ref{tab:x0_ablation}. Based on the experimental results, we adopt Strategy (II) for the sampling process of FastScoreHMR.

\begin{table}[!htb]
\centering
\caption{Different Noise Level and DDIM Step Size Combinations on 3DPW Dataset. Entries are PA-MPJPE in mm. During Training, the Shortcut Model Has a Total of 256 Diffusion Steps.}
\label{tab:param_ablation}
\begin{tabular}{lcccc}
\toprule
Noise Level $\tau$ / Step Size $\Delta t$ & 2 & 4 & 8 & 16 \\
\midrule
4 & 54.1 & 54.7 & - & - \\
8 & 53.2 & 53.6 & 54.9 & - \\
16 & 52.1 & 52.1 & 52.8 & 55.3 \\
32 & 52.0 & 51.3 & 51.4 & 51.6 \\
64 & 53.2 & 52.0 & 51.5 & 51.5 \\
\bottomrule
\end{tabular}

\end{table}

We observe that several parameters used by FastScoreHMR in Sec.~\ref{shortcutmodel} impact both output quality and inference time. Specifically, noise level $\tau$, and DDIM step size $\Delta t$ directly influence the performance. As expected, higher noise levels and smaller DDIM step sizes generally lead to more sampling steps, often resulting in improved generation quality at the expense of increased computational time. Our objective is to identify the optimal parameter configuration that preserves generation quality while minimizing inference time.

The experimental results for different combinations of noise level and DDIM step size are presented in Table~\ref{tab:param_ablation}.

Based on the experimental results, we select the parameter combination of noise level 32 and DDIM step size 8, which provides an optimal balance between inference efficiency and output quality.

\begin{table}[!htb]
\centering
\caption{Comparison of different methods on 3DPW dataset. PA-MPJPE is in mm. Speed is measured by inference time per frame. For the optimization methods using HMR 2.0 predictions, the table reports the extra optimization time.}
\label{tab:comparison}
\begin{tabular}{lcc}
\toprule
Method  & PA-MPJPE (\(\downarrow\)) & Time per frame (\(\downarrow\)) \\
\midrule
LGD \citep{LGDpaper}  & 55.9 & 120ms \\
LFMM \citep{LFMMpaper}  & 52.2 & 150ms \\
HMR2 \citep{HMR2_re}  & 54.3 & $\sim$25ms \\
\hspace{2pt} + SMPLify \citep{SMPLify_op}  & 60.1 & $\sim$1minute \\
\hspace{2pt} + fitting \citep{ProHMRpaper}  & 55.1 & $\sim$1s \\
\hspace{2pt} + ScoreHMR \citep{ScoreHMRpaper}  & 51.1 & 50ms \\
\hspace{2pt} + consistency & 52.8 & 12ms \\
\hspace{2pt} + FastScoreHMR (ours)  & 51.4 & 2.5ms \\
\bottomrule
\end{tabular}

\end{table}

\subsection{Comparison with Optimization Methods}
Table~\ref{tab:comparison} compares LGD and LFMM, which fit a body model from a canonical initialization \citep{LGDpaper,LFMMpaper}, with methods that refine an HMR 2.0b estimate \citep{HMR2_re,SMPLify_op,ProHMRpaper,ScoreHMRpaper}. The consistency-distilled model reduces refinement time from 50 to 12 ms, while its PA-MPJPE increases from 51.1 to 52.8 mm. FastScoreHMR takes 2.5 ms and reaches 51.4 mm. Including the roughly 25 ms initialization common to both ScoreHMR variants gives 75 ms per frame for ScoreHMR and 27.5 ms for FastScoreHMR.

\subsection{Qualitative Evaluation}
\begin{figure}[!htb]
  \begin{minipage}[b]{1.0\linewidth}
  \centering
  \centerline{\includegraphics[width=0.85\linewidth]{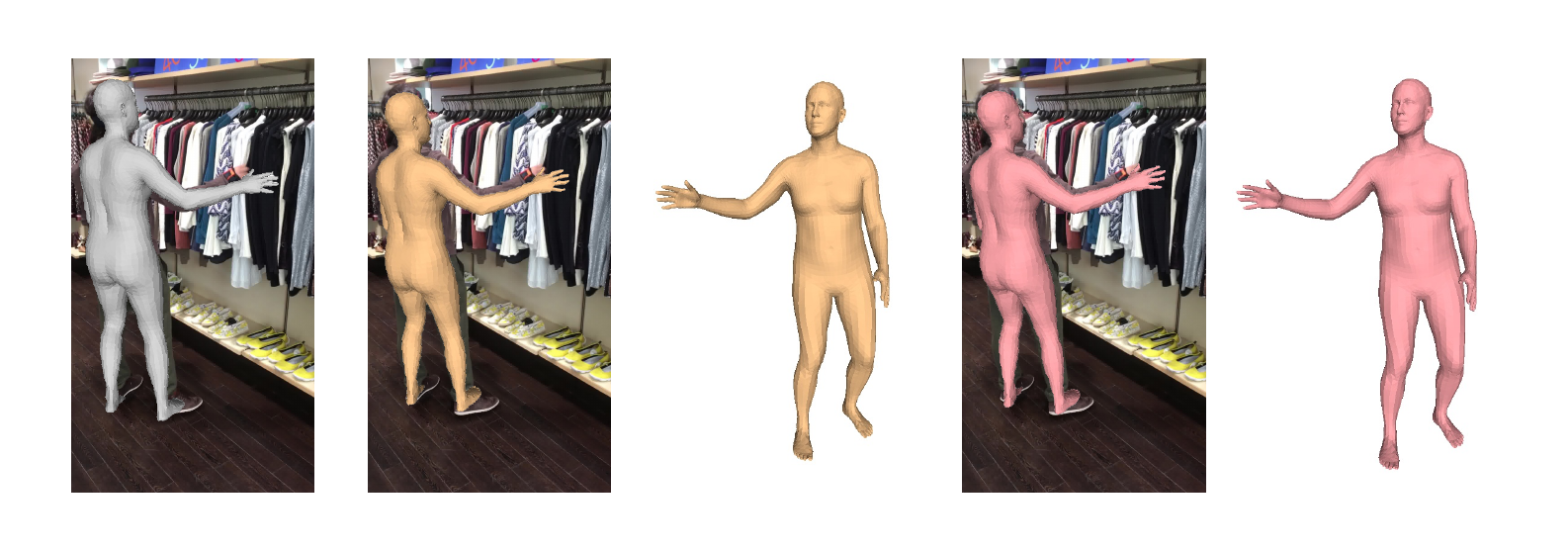}}
  
  \caption{Visualization of body model fitting results. \textbf{Grey:} HMR2.0 \citep{HMR2_re}. \textbf{Yellow:} ScoreHMR \citep{ScoreHMRpaper}. \textbf{Pink:} FastScoreHMR. The MPJPE results of HMR2.0 / ScoreHMR / FastScoreHMR are 55.1mm / 51.3mm / 51.3mm.}
  
  \label{fig:comparison}
\end{minipage}
\end{figure}

Figure~\ref{fig:comparison} shows how the two refinement methods change the initial HMR 2.0 mesh for the examples pictured. Both retain similar body configurations. Table~\ref{tab:comparison} reports aggregate errors across 3DPW.

\section{Conclusion}

FastScoreHMR accelerates monocular mesh recovery by training a step-size-conditioned denoiser and refining an initial pose with image-keypoint guidance. On 3DPW, the method trades a 0.3 mm increase in PA-MPJPE relative to ScoreHMR for a reduction in refinement time from 50 to 2.5 ms. The initial regressor accounts for about 25 of the resulting 27.5 ms per frame. Whether the same trade-off holds for other 3D vision tasks remains an open question.